\pdfoutput=1
\PassOptionsToPackage{table}{xcolor}
\documentclass[10pt,twocolumn,letterpaper]{article}
\usepackage[pagenumbers]{cvpr}
\usepackage{booktabs,amsmath,amssymb,graphicx,xspace,xcolor,array}
\definecolor{cvprblue}{rgb}{0.21,0.49,0.74}
\usepackage[breaklinks,colorlinks,allcolors=cvprblue]{hyperref}
\def\confName{CVPR}
\def\confYear{2027}

\newcommand{\Groute}{\Delta_{\mathrm{route}}}
\newcommand{\Gfeat}{\Delta_{\mathrm{feat}}}
\newcommand{\hit}{\emph{hit}\xspace}
\definecolor{shadefull}{HTML}{F1EFEA}
\colorlet{shade}{shadefull}
\newcommand{\refrow}{\rowcolor{shade}}
\newcommand{\collection}[1]{\par\vspace{0.6ex}\noindent\textbf{#1}}
\newcommand{\extimg}{$^\dagger$}
\newcommand{\withmem}{$^\ddagger$}
\newcommand{\llmtxt}{$^\S$}

\title{Where Did the Stability-Plasticity Dilemma Go?\\Rethinking Continual CLIP Benchmarks}
\author{Yasser Benigmim$^{1}$
 \quad Imad Eddine Marouf$^{2}$ \quad  Stéphane Lathuilière$^{1}$ \quad  Karteek Alahari$^{1}$ 
{}\\
$^1$ Inria, Univ. Grenoble Alpes, CNRS, LJK, France \quad \\ $^2$ LTCI, Télécom Paris, Institut Polytechnique de Paris, France
}

\begin{document}
\maketitle

\begin{abstract}
Continual learning with large pre-trained models has converged on parameter-efficient fine-tuning of a nearly frozen model. In open-domain continual learning (ODCL), most methods train one light module per task, which removes forgetting, and route each test image to it, so the stability-plasticity dilemma rests on routing alone. We show that routing is so easy that a simple baseline, RouteDumb, made of zero-shot CLIP, one linear probe per task and a linear discriminant analysis router, outperforms every published method without ever facing the dilemma. We argue that the current benchmarks do not measure how methods face the dilemma. We explain this with two gaps measured against joint fine-tuning, the routing gap and the feature gap, both small because the current datasets are easy to discriminate and close to the pre-training data. We therefore keep the setting and replace its datasets with six collections that lie far from the pre-training data and whose tasks share their acquisition conditions, which makes them hard to tell apart. We evaluate the published ODCL and CIL methods on these collections: modules learned in isolation now forget through routing errors, and every method remains below joint fine-tuning, so that the dilemma returns. Our code is available at \href{https://github.com/yasserben/RouteDumb}{\texttt{github.com/yasserben/RouteDumb}}.
\end{abstract}

\section{Introduction}

\begin{figure}[t]
\centering
\includegraphics[width=\linewidth]{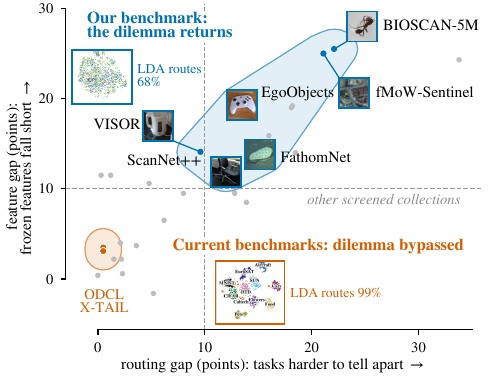}
\caption[Where did the dilemma go?]{\textbf{Where did the dilemma go?} Each collection is placed by its routing gap (how much better joint fine-tuning routes a test image to its task than an LDA router on frozen CLIP features) and feature gap (how much better it classifies the image than a linear probe on these features). On the current benchmarks, both gaps are near zero: routing is easy, as frozen features separate the datasets (bottom inset). On our six collections, both are large: routing is hard, as the tasks mix (top inset), and the dilemma returns.}
\label{fig:teaser}
\end{figure}

Learning a sequence of tasks confronts a model with the stability-plasticity dilemma, in which the same parameters must change to learn each new task (plasticity) and stay in place to retain the previous ones (stability)~\cite{grossberg1982studies,mccloskey1989catastrophic,french1999catastrophic,mermillod2013stability}. Approaches to this problem, such as replay~\cite{rebuffi2017icarl,chaudhry2019tiny,buzzega2020der}, regularization~\cite{kirkpatrick2017ewc,zenke2017si,li2017lwf}, and parameter isolation~\cite{rusu2016progressive,mallya2018packnet,serra2018hat}, each trade one property for the other~\cite{delange2022survey,wang2024comprehensive}.

Large pre-trained models changed the starting point, including vision transformers pre-trained on ImageNet-21K~\cite{dosovitskiy2021vit,ridnik2021imagenet21k} or vision-language models such as CLIP~\cite{radford2021clip}. Their features, learned on millions of image-text pairs, are robust and general, so that a new task rarely requires new features, and updating them risks losing their zero-shot ability~\cite{marouf2026decoupledmodeconnectivitybasetonovel,wang2026mergetune}. Continual learning with pre-trained models has therefore moved to parameter-efficient learning on a nearly frozen model, through light modules such as adapters, LoRA~\cite{hu2022lora}, prompts or linear heads~\cite{zhou2025aper}. Continual image classification with these models is studied in two settings. In class-incremental learning (CIL), one dataset is split into random groups of classes learned in sequence, and a test image is classified among all classes seen so far. In multi-domain task-incremental learning (MTIL)~\cite{zheng2023zscl}, a vision-language model such as CLIP learns a sequence of datasets, and a test image is classified among the classes of its own dataset, which is given at test time.

We focus on open-domain continual learning (ODCL)~\cite{li2024coleclip}, the more challenging variant of MTIL in which the dataset of a test image is not given, so that the model must infer it from the image. Most ODCL methods train one module per dataset and a router that discriminates between datasets~\cite{yu2024moeadapters,li2024coleclip,lu2025dpeclip,gao2026condu,xu2024rail,luo2025lada}. Each module learns only its own dataset and is then frozen; we call this \emph{isolation}, and it prevents forgetting. At test time, the router avoids \emph{dataset confusion} by first predicting the dataset of the test image and then handing the image to the corresponding module. Isolation thus guarantees stability by construction, and the whole dilemma moves to the router. A method can forget only through routing errors, when its router sends an image to the wrong module.

We argue that current benchmarks leave the stability-plasticity dilemma untested, because routing, on which the dilemma rests, is an easy task. Each dataset carries its own signature (\eg, sensor, framing, resolution)~\cite{torralba2011unbiased}, so that a simple class-statistics router sends almost every test image to its own dataset. The datasets also lie close to the pre-training distribution of CLIP, so that learning each of them in isolation is not difficult either. As evidence, we introduce RouteDumb, a simple baseline made of zero-shot CLIP, one linear probe per task and a router based on linear discriminant analysis (LDA). RouteDumb never faces the dilemma, and outperforms every published ODCL method \mbox{(Table~\ref{tab:decomp})}.

Although this setting is relevant, we show that the corresponding datasets are not sufficiently challenging. We assess their difficulty with two metrics, both measured against joint fine-tuning. The routing gap $\Groute$ is how much more often joint fine-tuning assigns a test image to its own task than an LDA router on frozen features; it measures whether routing is hard. The feature gap $\Gfeat$ is the accuracy that joint fine-tuning gains over a linear probe trained jointly on frozen features; it measures whether frozen features suffice. On ODCL, both gaps are small ($\Groute=0.5$ and $\Gfeat=3.5$ points; Figure~\ref{fig:teaser}, lower left).

The dilemma returns when the tasks come from one collection and share its acquisition conditions, so that no signature discriminates them, and when the collection lies far from the pre-training data, so that frozen features no longer suffice. Our benchmark therefore keeps the setting and gathers six such collections, selected among more than twenty, on which both gaps are large (Figure~\ref{fig:teaser}).
Three of them, EgoObjects (first-person view), ScanNet++ (indoor scenes) and VISOR (kitchen activities), show everyday objects in unfamiliar images. As zero-shot CLIP recognizes their classes, they serve as ODCL benchmarks, in which a method must also preserve this zero-shot ability on the tasks not yet learned. The three others, FathomNet (deep-sea imagery), BIOSCAN-5M (insect specimens) and fMoW-Sentinel (satellite images), come from science fields. There, zero-shot CLIP stays close to chance; we use them for CIL, where they measure how well a method learns new features and retains them. On all six collections, the published methods remain below joint fine-tuning, and the best ones adapt the image encoder of CLIP.

\noindent Our contributions are three-fold:
\begin{itemize}
  \item We show that the current ODCL benchmark does not require facing the stability-plasticity dilemma: routing is easy on its datasets, and RouteDumb, our baseline, ranks above every published method.
  \item We introduce the routing and feature gaps, two metrics of dataset difficulty measured against joint fine-tuning, and show that both are small on the current ODCL datasets.
  \item We propose a new benchmark that brings the dilemma back. It keeps the setting and replaces its datasets with six collections on which both gaps are large. There, isolation no longer prevents forgetting, and every published method falls short of joint fine-tuning.
\end{itemize}

\begin{table*}[t]
\centering
\small
\caption{\textbf{ODCL on the current 11 datasets}: \emph{Last} per dataset, then \emph{Last}, \emph{Transfer} and \emph{Avg} (\%). RouteDumb, a simple baseline that never faces the dilemma, ranks first in \emph{Last} and \emph{Avg}. Best method per column in bold. \extimg: external image set.}
\label{tab:decomp}
\setlength{\tabcolsep}{3.35pt}
\begin{tabular}{l ccccccccccc ccc}
\toprule
 & \multicolumn{11}{c}{Last per dataset} & & & \\
\cmidrule(lr){2-12}
Method & Aircraft & Caltech & CIFAR & DTD & EuroSAT & Flowers & Food & MNIST & Pets & Cars & SUN & Last & Transfer & Avg \\
\midrule
\refrow Zero-shot CLIP~\cite{radford2021clip} & 24.4 & 63.7 & 41.0 & 39.3 & 53.0 & 70.0 & 88.4 & 39.6 & 88.9 & 64.5 & 63.3 & 57.8 & 69.4 & 61.0 \\
\midrule
ZSCL~\cite{zheng2023zscl}\extimg & 42.5 & 64.4 & 67.2 & 54.8 & 89.7 & 90.4 & 91.7 & 95.8 & 93.4 & 85.2 & 78.3 & 77.6 & 68.0 & 71.8 \\
DPeCLIP~\cite{lu2025dpeclip} & 49.9 & 84.2 & \textbf{83.2} & 71.1 & \textbf{97.0} & 95.8 & 92.0 & \textbf{99.4} & \textbf{93.9} & 84.5 & 80.2 & 84.6 & 69.1 & 76.1 \\
CoLeCLIP~\cite{li2024coleclip} & {47.9} & {73.8} & {66.8} & {70.4} & {81.0} & {95.5} & {90.8} & {92.8} & {93.7} & {82.9} & {78.7} & {79.5} & {68.5} & {73.5} \\
ConDU~\cite{gao2026condu} & 45.5 & 62.8 & 82.7 & 68.7 & 93.6 & 93.0 & 90.5 & 97.0 & 93.8 & 85.4 & 76.0 & 80.8 & \textbf{70.3} & 75.0 \\
MoE-Adapters~\cite{yu2024moeadapters}\extimg & \textbf{53.4} & 69.3 & 80.4 & 70.1 & 82.2 & \textbf{97.0} & 88.8 & 98.2 & 89.0 & 86.0 & 77.5 & 81.1 & 67.2 & 74.2 \\
\textbf{RouteDumb (ours)} & 52.7 & \textbf{94.0} & 82.5 & \textbf{74.0} & 96.0 & 96.6 & \textbf{92.7} & 98.8 & 93.4 & \textbf{87.2} & \textbf{82.2} & \textbf{86.4} & 69.4 & \textbf{77.4} \\
\midrule
\refrow Joint fine-tuning & 71.8 & 97.0 & 90.3 & 76.2 & 98.9 & 96.2 & 92.4 & 99.7 & 94.2 & 91.0 & 82.5 & 90.0 & -- & -- \\
\bottomrule
\end{tabular}
\end{table*}

\section{Related work}
\label{sec:related}

\paragraph{Open-domain continual learning (ODCL).}
ZSCL~\cite{zheng2023zscl} introduced MTIL, a sequence of 11 datasets learned by CLIP. CoLeCLIP~\cite{li2024coleclip} then named this problem ODCL, with the task either given at test time (ODCL-TIL, \ie, MTIL) or withheld (ODCL-CIL). We write ODCL for the task-withheld case, which ConDU~\cite{gao2026condu} calls task-agnostic MTIL. X-TAIL~\cite{xu2024rail} is a very close setting, whose candidates also include the classes of the datasets not yet learned, and on which LADA~\cite{luo2025lada} is the state of the art. Most later methods train per-task modules and select one at test time: MoE-Adapters~\cite{yu2024moeadapters} selects adapters with per-task autoencoders, DIKI~\cite{tang2024diki} selects prompts with per-task feature distributions, DPeCLIP~\cite{lu2025dpeclip} routes with class prototypes, and ConDU fuses per-task experts into one model and votes among them. In contrast to these works, we propose no new module, and show that a linear probe per task behind a class-statistics router suffices on the current datasets.

\paragraph{Class-incremental learning (CIL).}
With a pre-trained model, many CIL methods keep the encoder frozen and learn either prompts, starting with L2P~\cite{wang2022l2p,wang2022dualprompt,smith2023codaprompt,wang2022sprompts}, or a head on its features~\cite{janson2022simple,thengane2022continualclip,zhou2025aper}. Others adapt the backbone~\cite{zhou2024ease,zhang2023slca,zhang2024slcapp,marouf2024cofima,liang2024inflora} or build on CLIP~\cite{wang2023attriclip,zhou2025proof,huang2024rapf,huang2025mgclip,gr4cil}. Yet the strongest results come from heads computed in closed form from feature statistics~\cite{cao2026statistics}, such as those of RanPAC~\cite{mcdonnell2023ranpac} and RanDumb~\cite{prabhu2024randumb}, on a frozen encoder or after first-session adaptation (FSA), which adapts it on the first task only~\cite{panos2023fsa,marouf2025enhancingplasticitysessionadaptation}. In CIL, a simple baseline on frozen features is thus already known to be hard to outperform, and we make the same observation in ODCL.

\paragraph{Rethinking benchmarks.}
GDumb~\cite{prabhu2020gdumb} and RanDumb~\cite{prabhu2024randumb} are deliberately naive learners that match the state of the art and question their benchmarks. RouteDumb makes the same point for continual learning with CLIP. Kim \etal~\cite{kim2022theoretical} decompose class-incremental accuracy into task-identification and within-task accuracy, which we use to diagnose benchmarks. APER~\cite{zhou2025aper} and FoMo-in-Flux~\cite{udandarao2024practitioner} evaluate pre-trained models on data far from their pre-training distribution, others build tasks from a semantic hierarchy~\cite{ramasesh2021anatomy,santurkar2021breeds}, and Kumar \etal~\cite{kumar2022finetuning} compare fine-tuning with linear probing on frozen features; our feature gap turns this comparison into a property of a benchmark. None of these works measures how hard routing is. Closest to us, routing was recently reported to be nearly solved in continual instruction tuning of multimodal LLMs~\cite{routingsaturation2026,benchmarkenough2026}. We make this measurement for continual learning with vision-language models, against joint fine-tuning, and propose an ODCL benchmark where routing is hard.

\begin{figure*}[t]
\begin{minipage}[t]{0.48\textwidth}
\centering
\includegraphics[width=\linewidth]{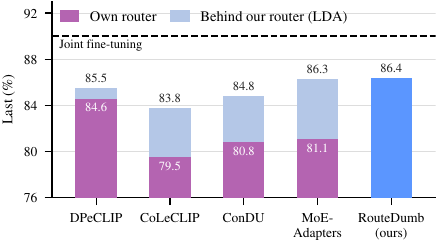}
\caption{\textbf{Swap test on ODCL.} \emph{Last} (\%) of each method with its own router and with its per-task modules behind the LDA router of RouteDumb. Behind the same router, no method outperforms RouteDumb: routing sets the ranking.}
\label{fig:swaps}
\end{minipage}\hfill
\begin{minipage}[t]{0.48\textwidth}
\centering
\includegraphics[width=\linewidth]{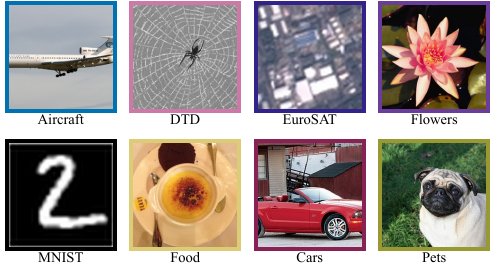}
\caption{\textbf{Eight ODCL datasets}: one image from each of FGVC-Aircraft, DTD, EuroSAT, Flowers, MNIST, Food-101, Stanford Cars and Oxford Pets. Each dataset is acquired under its own conditions, which leave a signature in its images.}
\label{fig:odcl_mosaic}
\end{minipage}
\end{figure*}

\section{Diagnosing the current benchmarks}
\label{sec:baseline}

\subsection{Preliminaries}
\label{sec:prelim}

\paragraph{ODCL.}
A \emph{setting} fixes what the model learns in sequence and what it is given at test time; a \emph{benchmark} is a setting together with the datasets it is evaluated on. A model learns a sequence of datasets $\mathcal{D}_1,\dots,\mathcal{D}_T$ with class sets $\mathcal{Y}_1,\dots,\mathcal{Y}_T$; in ODCL, a task is a group of classes learned together, and each dataset of the current benchmark is one task. The ODCL benchmark chains the 11 datasets of MTIL~\cite{zheng2023zscl} in their Order I (Table~\ref{tab:decomp}). After step $t$, a test image of any learned task is classified among $\mathcal{Y}_{\le t}=\bigcup_{s\le t}\mathcal{Y}_s$, without its task being given, and an image of a task not yet learned is classified among the classes of its own task. Let $a_{t,s}$ denote the accuracy on task $s$ after step $t$. 
We report, as in MTIL~\cite{zheng2023zscl}, $\mathit{Last}=\tfrac{1}{T}\sum_{s=1}^{T}a_{T,s}$, the accuracy after the final step; $\mathit{Avg}=\tfrac{1}{T^2}\sum_{t=1}^{T}\sum_{s=1}^{T}a_{t,s}$, the mean over all entries of the accuracy matrix; and $\mathit{Transfer}=\tfrac{1}{T-1}\sum_{s=2}^{T}\tfrac{1}{s-1}\sum_{t=1}^{s-1}a_{t,s}$, the accuracy on tasks before they are learned, which measures how well a method preserves the zero-shot ability of CLIP. Appendix~\ref{app:mtil} details the evaluation rules of ODCL and X-TAIL.

\paragraph{CIL.}
One dataset with classes $\mathcal{Y}$ is split into $T$ disjoint groups $\mathcal{Y}_1,\dots,\mathcal{Y}_T$, learned in sequence, each of which is a task. After step $t$, a test image is classified among $\mathcal{Y}_{\le t}$, and \emph{Last} is the accuracy over all test images after step $T$.

In both settings, the backbone is CLIP ViT-B/16 with OpenAI weights for every method, including those designed for ImageNet-21K backbones such as RanPAC. Unless stated otherwise, our results are means over 3 seeds. 

\paragraph{RouteDumb.}
\label{sec:routedumb_def}
Our baseline combines zero-shot CLIP, a linear probe per task and an LDA router. For each task $t$, it trains a linear probe on frozen image features, adds its logits to those of zero-shot CLIP over $\mathcal{Y}_t$, and freezes it once the task ends. The router is an LDA classifier on frozen features, with one mean per class and one covariance matrix shared by all classes. It sends a test image to the task $\hat t$ of its highest-scoring class, and RouteDumb predicts among $\mathcal{Y}_{\hat t}$ only. An image of a task not learned yet is classified by zero-shot CLIP alone. No shared parameter is trained, and no image is stored.

\paragraph{Reference.}
\label{sec:reference_def}
As a reference, we use \emph{joint fine-tuning}: we fully fine-tune the image encoder on the training data of all tasks at once, with a single head initialized from the class text embeddings, and evaluate it among all classes, without the task. Joint fine-tuning is what a continual learner would reach if it forgot nothing and could revisit every training image: it has full plasticity and no stability constraints.

\subsection{ODCL}
\label{sec:baseline_mtil}

\paragraph{RouteDumb outperforms the published methods.}
We report the results on ODCL in Table~\ref{tab:decomp}. RouteDumb outperforms every published method in \emph{Last} and \emph{Avg}, with a \emph{Last} of 86.4 against 84.6 for DPeCLIP, the strongest of them. It is also among the lightest methods in memory, second only to CoLeCLIP (Table~\ref{tab:anatomy}). On X-TAIL~\cite{xu2024rail}, it is on par in \emph{Last} with LADA~\cite{luo2025lada}, its state of the art (Appendix~\ref{app:xtailres}).

\paragraph{Generalization to unseen tasks.}
We measure generalization to the datasets not learned yet with the \emph{Transfer} metric. An image of such a dataset is classified among its own classes, and every published method but ZSCL keeps the pre-trained weights of CLIP and relies on zero-shot CLIP for such an image. Consequently, \emph{Transfer} barely separates the methods: it stays at or slightly below that of zero-shot CLIP (67.2 to 69.1, against 69.4), which RouteDumb matches by construction. ConDU alone exceeds it (70.3) by averaging its experts with the zero-shot model, at a cost of 5.6 points in \emph{Last} (Table~\ref{tab:decomp}).

\subsection{Why the baseline wins}
\label{sec:swap}

\paragraph{Routing sets the ranking.}
To separate what a method gains in routing from what it gains in its per-task modules, we place the modules of each method behind the LDA router of RouteDumb and evaluate them again (Figure~\ref{fig:swaps}). CoLeCLIP gains 4.3 points, ConDU 4.0 and MoE-Adapters 5.2, whereas DPeCLIP, whose prototype router already finds the right dataset for 98.6\% of the images, gains 0.9. Once the router is shared, no method is above RouteDumb, whose modules are linear probes, and the spread between methods shrinks from 6.9 points as run (79.5 to 86.4) to 2.6 points (83.8 to 86.4). The ranking on ODCL is thus set mostly by routing, and an LDA router on frozen features routes better than the routers of most methods.

\begin{figure}[t]
\centering
\includegraphics[width=\linewidth]{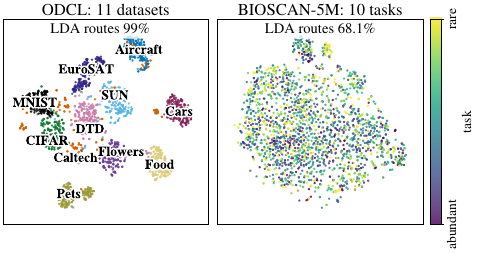}
\caption{\textbf{Frozen CLIP features (t-SNE)} separate the 11 ODCL datasets (left) but not the 10 tasks of BIOSCAN-5M (right). Percentages: test images that LDA routes to their own task.}
\label{fig:odcl_lda}
\end{figure}

\paragraph{Routing among datasets is easy.}
Separating datasets is a coarse problem. Each dataset is acquired under its own conditions, such as source, sensor, framing and resolution, which leave a signature in its images~\cite{torralba2011unbiased}: an aircraft photograph, a texture, a satellite tile and a handwritten digit are readily distinguished (Figure~\ref{fig:odcl_mosaic}). Frozen CLIP features already capture this signature: the datasets form separate clusters (Figure~\ref{fig:odcl_lda}, left). Routing therefore requires only class statistics: a nearest-class-mean (NCM) router and the LDA router of RouteDumb, which store no image, route about 99\% of the ODCL test images to their own dataset with all training images. A few images per class suffice: NCM reaches 96.9\% with one image per class, and LDA 97.9\% with two (Appendix~\ref{app:routedumb}); X-TAIL behaves similarly. Routing among datasets therefore needs neither a trained router nor stored images, and it leaves almost no dataset confusion for a method to resolve.

\subsection{The routing and feature gaps}
\label{sec:diag}

The swap test shows that routing sets the ranking. We now measure both parts of the continual problem. On ODCL, routing avoids dataset confusion at test time, and isolation prevents forgetting at training time. The continual problem then consists of two parts: identifying the task of a test image, and learning each task in isolation. We quantify the difficulty of each part against joint fine-tuning, as accuracy differences in points.

\label{sec:groute}
The first part is routing: identifying the task of a test image at inference. We measure its difficulty with the hit rate (\hit for short), the share of test images whose predicted class belongs to their own task, and define the \emph{routing gap}:
\begin{equation}
\Groute \;=\; \mathrm{hit}(\text{joint FT}) - \mathrm{hit}(\text{LDA}),
\label{eq:groute}
\end{equation}
where $\mathrm{hit}(\text{joint FT})$ is the \hit of joint fine-tuning, which predicts among all classes, and $\mathrm{hit}(\text{LDA})$ that of the LDA router of RouteDumb. A large $\Groute$ means that routing is hard: a simple router such as LDA falls far short of what joint fine-tuning achieves. A small $\Groute$ means that routing is easy, \ie, the tasks are easy to separate, so that a method that learns each task in its own module behind a simple router sidesteps the stability-plasticity dilemma.

\label{sec:gfeat}

The second part is learning features that separate the classes of each task. To measure how much this requires adapting the encoder, we train a \emph{joint linear probe}: a linear head trained on all tasks at once with the recipe of joint fine-tuning, the only difference being that the encoder stays frozen. The \emph{feature gap} is
\begin{equation}
\Gfeat \;=\; A(\text{joint FT}) - A(\text{joint linear probe}),
\label{eq:gfeat}
\end{equation}
where $A$ is \emph{Last} with the task withheld. Since only the encoder differs, $\Gfeat$ measures what plasticity of the encoder buys. A small $\Gfeat$ means that adapting the encoder brings little: frozen features are nearly as good as fine-tuned ones, so that a method that freezes the encoder obtains perfect stability at almost no cost in plasticity. A large $\Gfeat$ means that adapting the encoder pays: to approach joint fine-tuning, a method must update the shared encoder and give up part of its stability. This is precisely the situation in which the stability-plasticity dilemma returns, since the encoder is shared by all tasks.

The two gaps are not independent: an image that frozen features assign to another task and that joint fine-tuning classifies correctly counts in both. $\Gfeat$ depends on the data alone, whereas $\Groute$ depends also on the division into tasks: it indicates whether the errors of frozen features cross task boundaries, where isolation cannot correct them.

\subsection{Both gaps are small on the current datasets}
\label{sec:mtil}
We report both gaps on the current datasets in Table~\ref{tab:twogap_new} (shaded row). On ODCL, the LDA router identifies the dataset of 98.9\% of the test images, against 99.4\% for joint fine-tuning, a routing gap of 0.5 points, and a probe on frozen features comes within 3.5 points of joint fine-tuning (86.5 against 90.0): freezing the encoder costs little, and there is little incentive to adapt it.  SigLIP~\cite{zhai2023siglip} and SigLIP 2~\cite{tschannen2025siglip2} (at most 0.7 and 2.7 points for the routing and feature gaps) give the same picture, so this finding is not specific to CLIP. X-TAIL gives the same picture as well (Appendix~\ref{app:cil}).

\begin{table}[t]
\centering
\caption{\textbf{Routing and feature gaps} on the current ODCL datasets (shaded) and on our collections, for three backbones.}
\label{tab:twogap_new}
\setlength{\tabcolsep}{2.6pt}\footnotesize
\begin{tabular}{l cc cc cc}
\toprule
 & \multicolumn{2}{c}{CLIP} & \multicolumn{2}{c}{SigLIP~\cite{zhai2023siglip}} & \multicolumn{2}{c}{SigLIP 2~\cite{tschannen2025siglip2}} \\
\cmidrule(lr){2-3}\cmidrule(lr){4-5}\cmidrule(lr){6-7}
 & $\Gfeat$ & $\Groute$ & $\Gfeat$ & $\Groute$ & $\Gfeat$ & $\Groute$ \\
\midrule
\refrow ODCL (11 datasets) & 3.5 & 0.5 & 2.7 & 0.7 & 2.0 & 0.6 \\
\midrule
EgoObjects & 19.3 & 13.5 & 28.5 & 24.0 & 30.4 & 24.9 \\
ScanNet++ & 11.9 & 12.0 & 25.6 & 25.6 & 27.6 & 27.5 \\
VISOR & 14.1 & 9.6 & 18.7 & 15.0 & 22.9 & 18.2 \\ \midrule
FathomNet & 13.8 & 15.2 & 20.7 & 22.0 & 22.7 & 23.0 \\
BIOSCAN-5M & 25.5 & 22.1 & 30.5 & 32.4 & 35.4 & 35.4 \\
fMoW-Sentinel & 25.0 & 21.1 & 25.3 & 23.1 & 28.5 & 26.3 \\
\bottomrule
\end{tabular}
\end{table}
\paragraph{Sound settings, easy datasets.}
\label{sec:gaps_conclusion}
ODCL was designed to measure continual learning under the stability-plasticity dilemma, and it asks a sound question through its evaluation rules (task withheld, scoring over the classes seen so far). Its current datasets, however, answer this question too easily. The benchmark chains unrelated datasets in an order that no deployed model meets, and each dataset carries its own signature and lies close to the pre-training distribution, so that a probe per dataset behind a simple router is close to optimal. This is why RouteDumb comes first. The common practice of keeping the encoder frozen thus follows from the datasets, and the setting does not require it. The same study on CIL leads to a similar conclusion (Appendix~\ref{app:cil}). A benchmark that measures how a method faces the stability-plasticity dilemma should keep the settings and use datasets on which both gaps are large.

\section{Where the dilemma returns}
\label{sec:where}

\subsection{Conditions on the datasets}
\label{sec:needs}

\begin{figure*}[t]
\centering
\includegraphics[width=\textwidth]{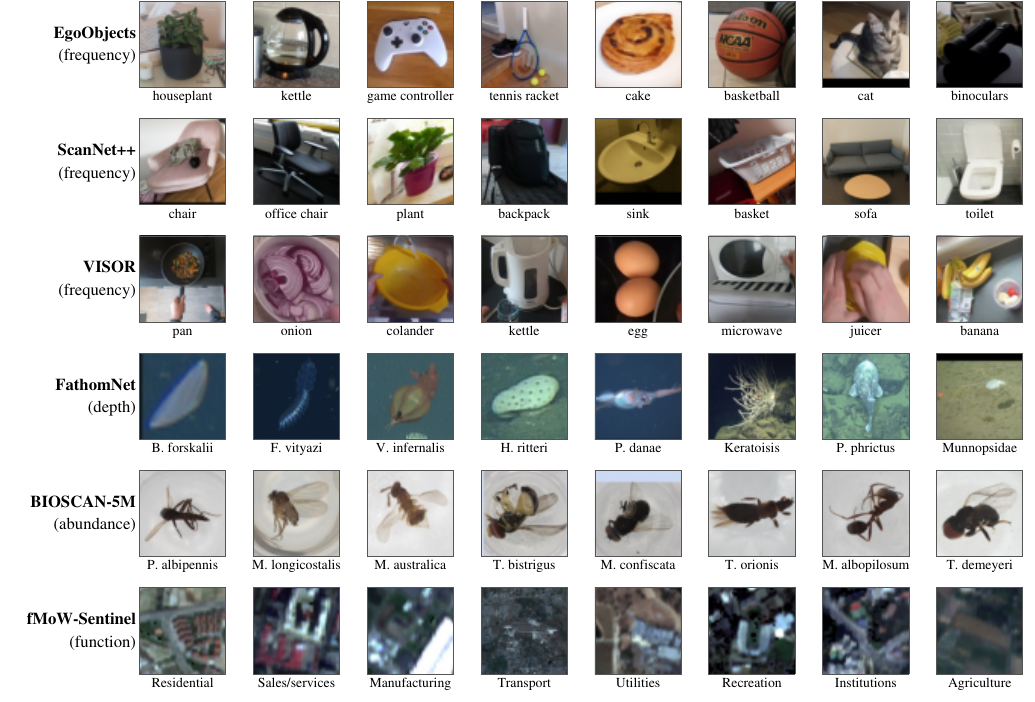}
\caption{\textbf{The six collections of our benchmark}, one per row, with the rule that divides it into tasks. Each image comes from a different task and is labeled with its class. Tasks of a collection share its acquisition conditions and carry no signature.}
\label{fig:streams}
\end{figure*}

We propose a new benchmark that keeps the ODCL and CIL settings and changes their datasets. For the dilemma to return, the datasets must meet two conditions in both settings. \emph{(i) Tasks hard to discriminate.} We obtain this by removing the signature: instead of chaining many unrelated datasets (Figure~\ref{fig:odcl_mosaic}), we divide one \emph{collection}, a single dataset, into tasks by its metadata. The tasks share its acquisition conditions, so that no signature separates them. Routing is then harder, as it involves discriminating between classes of the same collection. \emph{(ii) Far from pre-training.} The collection differs from the web images on which CLIP is pre-trained, so that a head on frozen features falls short. This translates into a large $\Gfeat$, and a method must adapt the encoder and give up part of its stability. Together with (i), it translates into a large $\Groute$, as frozen features confuse classes of different tasks, and routing no longer sidesteps the dilemma.

A CIL benchmark needs only these two conditions, as it evaluates only the tasks already learned, never the tasks to come. But ODCL scores the tasks not yet learned, through the \emph{Transfer} metric, and consequently needs a third one. \emph{(iii) Zero-shot is meaningful.} Zero-shot CLIP must recognize the classes of a task before it is learned. Otherwise, \emph{Transfer} starts near chance: there is no zero-shot ability to preserve, and it cannot separate the methods. When the three conditions hold, the two metrics show the two sides of the dilemma: \emph{Last} rewards adapting the encoder, and \emph{Transfer} shows what this adaptation does to the tasks not yet learned. In practice, conditions (ii) and (iii) pull against each other: data far from pre-training tends to hold classes that CLIP does not recognize, whether for their names (\eg, scientific names) or their scale (\eg, objects a few dozen pixels wide). Our benchmark therefore gathers collections that meet the three conditions, which we use for ODCL and CIL, and collections that meet only the first two, for CIL.

\subsection{The collections}
\label{sec:collections}

Our benchmark gathers six collections (Figure~\ref{fig:streams}), retained from more than twenty that we screened (Appendix~\ref{app:screen}). We divide each of them into tasks along an order given by its metadata, chosen for its realism; it routes almost as hard as a random division (Appendix~\ref{app:divisions}).

\collection{EgoObjects}~\cite{zhu2023egoobjects} contains videos of everyday objects recorded from a first-person view in daily settings. We crop the objects of its 268 categories, which we split into ten tasks by frequency, the number of annotated boxes in the whole release: an assistant worn by its user meets common objects first and rarer ones later, an order with which the official frequency tiers of the dataset agree.

\collection{ScanNet++}~\cite{yeshwanth2023scannetpp} contains high-resolution 3D scans of indoor scenes, such as offices, bedrooms and kitchens, with DSLR images and annotated objects. We crop the objects of 61 classes from its DSLR images, and split these classes into ten tasks by frequency, the number of objects in the training scenes, from common to rare: a robot exploring a building meets chairs before microwaves and toilets.

\collection{VISOR}~\cite{darkhalil2022visor} annotates with masks the objects handled in the first-person videos of EPIC-KITCHENS-100~\cite{damen2022epic}, recorded in kitchens. We crop the objects of 100 classes, which we split into ten tasks by frequency, the number of times the video narrations mention them, from frequent to rare.

\collection{FathomNet}~\cite{katija2022fathomnet} gathers expert-annotated images of marine organisms. We crop the boxes of 147 kinds of deep-sea organisms, mostly species, which we split into ten tasks by typical depth, from shallow to deep, the order in which a diving vehicle meets them (Figure~\ref{fig:streams}, fourth row).

\begin{figure}[t]
\centering
\includegraphics[width=\linewidth]{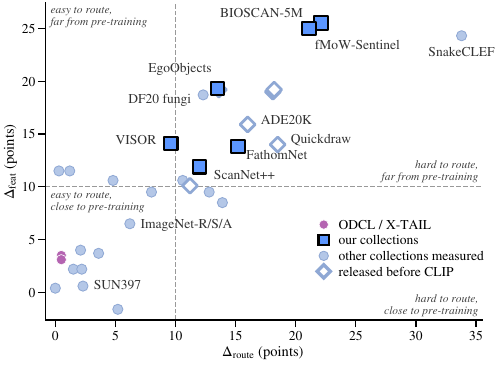}
\caption{\textbf{Routing gap against feature gap}. The six collections of our benchmark lie where both gaps are large. Most other collections in this region were released before CLIP (diamonds), which raises the risk that their images are in its pre-training data.}
\label{fig:twogap}
\end{figure}

\collection{BIOSCAN-5M}~\cite{gharaee2024bioscan5m} contains images of insects and other arthropods caught in Malaise traps, one specimen per image. We keep 482 species, with the specimen crops released with the dataset, and split them into ten tasks by their abundance in the trap catch, from abundant to rare, as a survey collects common species long before rare ones.

\collection{fMoW-Sentinel}~\cite{cong2022satmae} contains Sentinel-2 satellite images of the sites of fMoW~\cite{christie2018fmow} at 10 meters per pixel, so that a site spans a few dozen pixels. We keep 56 kinds of sites, which we split into eight tasks by their function in the land-based classification standards (LBCS) (\eg, residence, transportation, utilities, agriculture).

\noindent Appendix~\ref{app:collections} details how we build each collection. 

\subsection{Both gaps are large}
\label{sec:newgaps}

Conditions (i) and (ii) translate into the two gaps, which we report in Table~\ref{tab:twogap_new} and plot in Figure~\ref{fig:twogap}. The current benchmarks lie in the corner where both gaps are small, whereas the six collections of our benchmark all have both gaps large: $\Gfeat$ is at least 11.9 points and $\Groute$ at least 9.6 points on each of them, against 3.5 and 0.5 on ODCL, respectively. On most of the other collections that we screened, at least one gap is small, as images close to the pre-training distribution make $\Gfeat$ small, and broad or visually distinct groups make $\Groute$ small. Six further collections have both gaps large, and we set them aside for the risk of data contamination, \ie, that their images are in the pre-training data of CLIP: CUB-200 + NABirds, FGVC-Aircraft, DomainNet-Quickdraw~\cite{peng2019moment}, ADE20K~\cite{zhou2017ade} and fMoW-WILDS~\cite{christie2018fmow,koh2021wilds} were released before CLIP, and iNat-2021 Aves~\cite{vanhorn2021inat}, released two months after it, gathers photographs posted on iNaturalist in earlier years. Two others, SnakeCLEF~\cite{picek2023snakeclef} and DF20 fungi~\cite{picek2022df20}, also have both gaps large, and we leave them aside for their low accuracy ceiling and their few groups, respectively (Appendix~\ref{app:screen}).
The six collections keep both gaps large with both SigLIP backbones, with which both gaps are at least 15.0 points on every collection. Appendix~\ref{app:cil} gives the accuracies and \hit values behind these gaps.

\subsection{ODCL and CIL results}
\label{sec:odclres}

\begin{figure}[t]
\centering
\includegraphics[width=\linewidth]{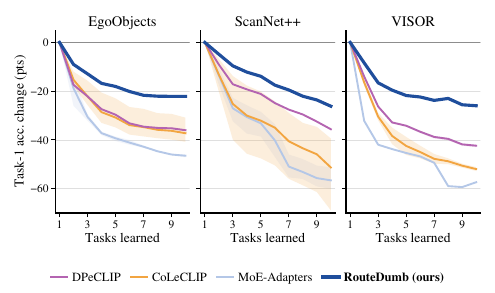}
\caption{\textbf{Forgetting through routing.} Change in accuracy on the first task as the later tasks are learned (task withheld). The later tasks attract the images of the first one, so that its accuracy falls for every method, including RouteDumb, whose modules never change. On ODCL, the curves stay near 0 (Appendix~\ref{app:cil}).}
\label{fig:forgetting}
\end{figure}

\paragraph{ODCL.}
EgoObjects, ScanNet++ and VISOR meet the three conditions: on a task not yet learned, scored among its own classes, zero-shot CLIP reaches 68.9, 81.7 and 62.8, respectively. We therefore propose them as new datasets for ODCL. Table~\ref{tab:odcl_everyday} reports \emph{Last}, \emph{Transfer} and \emph{Avg} of the methods on them.
In \emph{Last}, the best ODCL method is ZSCL on EgoObjects (51.9) and RouteDumb on ScanNet++ and VISOR (64.8 and 39.1). ZSCL, however, distills on an external image set, Conceptual Captions~\cite{sharma2018conceptual} (\extimg\ in the tables); without it, the best method on EgoObjects is ConDU (46.6), and RouteDumb is on par with zero-shot CLIP there (40.2 and 40.3). In \emph{Transfer}, DPeCLIP, CoLeCLIP and RouteDumb keep that of zero-shot CLIP, whereas ConDU and ZSCL, which also apply what they learned to the tasks not yet learned, exceed it by 1.9 to 7.4 points, and MoE-Adapters falls below it.

Considering only the ODCL methods that use no external images, the best methods thus remain 8.7, 13.3 and 11.8 points below joint fine-tuning on EgoObjects, ScanNet++ and VISOR, against 3.6 points on the current ODCL datasets (Table~\ref{tab:decomp}): ODCL is not saturated on these three collections. They leave room for new methods to outperform existing ones, which the current datasets no longer do.

\paragraph{Forgetting through routing.}
With one module per task, the whole dilemma lies in routing, which the current datasets make easy. On our collections, routing is hard (Figure~\ref{fig:forgetting}). As more tasks are learned, the router sends more and more images of the first task to the later ones, and the accuracy on the first task drops: by 22.1 points on EgoObjects and 26.2 on ScanNet++ for RouteDumb, which never updates a module once it is trained, and by 36.0 and 35.7 for DPeCLIP. The first task is thus forgotten although none of its weights changed. On the current ODCL datasets, the same curves stay flat (Appendix~\ref{app:cil}). Isolation therefore guarantees stability only as long as routing is easy, which is no longer the case on our collections.

\begin{table}[t]
\centering
\caption{\textbf{ODCL on EgoObjects, ScanNet++ and VISOR}: \emph{Last}, \emph{Transfer} (Tr.) and \emph{Avg} (\%). Best method per column in bold. \extimg: external image set.}
\label{tab:odcl_everyday}
\setlength{\tabcolsep}{1.6pt}\footnotesize
\begin{tabular}{l ccc ccc ccc}
\toprule
 & \multicolumn{3}{c}{EgoObjects} & \multicolumn{3}{c}{ScanNet++} & \multicolumn{3}{c}{VISOR} \\
\cmidrule(lr){2-4}\cmidrule(lr){5-7}\cmidrule(lr){8-10}
 & Last & Tr. & Avg & Last & Tr. & Avg & Last & Tr. & Avg \\
\midrule
\refrow Zero-shot CLIP & 40.3 & 68.9 & 54.8 & 48.3 & 81.7 & 67.0 & 26.9 & 62.8 & 45.5 \\
\midrule
ZSCL~\cite{zheng2023zscl}\extimg & \textbf{51.9} & \textbf{76.3} & \textbf{65.1} & 62.8 & 84.9 & 75.7 & 35.8 & 64.7 & 52.4 \\
DPeCLIP~\cite{lu2025dpeclip} & 42.4 & 68.9 & 57.0 & 60.0 & 81.7 & 73.7 & 33.1 & 62.8 & 50.0 \\
CoLeCLIP~\cite{li2024coleclip} & 43.1 & 68.8 & 57.5 & 56.4 & 81.7 & 72.4 & 35.4 & 62.8 & 51.5 \\
ConDU~\cite{gao2026condu} & 46.6 & 75.5 & 62.7 & 61.0 & \textbf{85.3} & \textbf{76.4} & 35.3 & \textbf{65.3} & 52.5 \\
MoE-Adapters~\cite{yu2024moeadapters}\extimg & 37.3 & 68.2 & 54.4 & 44.9 & 76.1 & 64.1 & 22.7 & 54.8 & 41.5 \\
\textbf{RouteDumb (ours)} & 40.2 & 68.9 & 56.0 & \textbf{64.8} & 81.7 & 75.6 & \textbf{39.1} & 62.8 & \textbf{53.1} \\
\midrule
\refrow Joint fine-tuning & 55.3 & -- & -- & 78.1 & -- & -- & 50.9 & -- & -- \\
\bottomrule
\end{tabular}
\end{table}
\paragraph{CIL.}
We evaluate the CIL methods on all six collections, as CIL scores only the classes already learned and requires no zero-shot ability. FathomNet, BIOSCAN-5M and fMoW-Sentinel serve this setting only: there, zero-shot CLIP is close to chance, as it neither recognizes Latin species names nor distinguishes sites a few dozen pixels wide. Table~\ref{tab:leaderboard} reports \emph{Last} of the CIL methods; Appendix~\ref{app:full} adds the ODCL methods. No method reaches joint fine-tuning: on each collection, the best one remains 3.4 (EgoObjects) to 20.7 points below it.

\paragraph{Adapting the encoder pays.}
In Table~\ref{tab:leaderboard}, the best method on every collection adapts the encoder (ZSCL, RanPAC w/ FSA or Sequential FT\withmem). RanPAC w/ FSA fine-tunes the encoder on the first task and then freezes it. It gains 1.8 to 17.7 points over RanPAC (frozen) and is the best method on four collections.  It is not an ODCL method: its head covers only the classes already learned, so that it has no \emph{Transfer}, which is why Table~\ref{tab:odcl_everyday} does not include it. Sequential fine-tuning adapts the encoder on every task. By itself, it forgets most of the past tasks. With 20 stored images per past class (Sequential FT\withmem), it is the best method on BIOSCAN-5M and the second best on EgoObjects, VISOR and FathomNet, 7.0 to 22.6 points above PROOF, which stores as many images.

Both have a limitation. Sequential FT\withmem\ stores images, and FSA does not adapt the encoder to the later tasks: RanPAC w/ FSA remains 5.8 to 20.7 points below joint fine-tuning. Reaching it requires a method that adapts the encoder on every task and retains what it learned without storing images, and that, in ODCL, also preserves the zero-shot ability measured by \emph{Transfer}. These requirements are the stability-plasticity dilemma that our collections measure.

\begin{table}[t]
\centering
\caption{\textbf{CIL on the six collections.} \emph{Last} (\%). \extimg: external image set; \withmem: 20 stored images per past class. FSA: encoder fine-tuned on the first task only. Bold: best method per column.}
\label{tab:leaderboard}
\setlength{\tabcolsep}{0.85pt}\footnotesize
\begin{tabular}{l cccccc}
\toprule
 & Ego. & ScanN. & VISOR & Fathom. & BIOSCAN & fMoW-S. \\
\midrule
\refrow Zero-shot CLIP & 40.3 & 48.3 & 26.9 & 1.8 & 0.7 & 6.8 \\
\midrule
Sequential FT & 14.6 & 16.6 & 7.9 & 11.9 & 10.0 & 11.4 \\
PROOF~\cite{zhou2025proof}\withmem & 41.4 & 58.1 & 35.3 & 57.2 & 54.5 & 15.9 \\
EASE~\cite{zhou2024ease} & 45.0 & 64.1 & 37.3 & 60.3 & 62.4 & 20.3 \\
RAPF~\cite{huang2024rapf} & 42.0 & 65.0 & 38.8 & 56.5 & 29.5 & 23.9 \\
MG-CLIP~\cite{huang2025mgclip} & 47.6 & 67.4 & 34.6 & 24.0 & 13.0 & 20.6 \\
ZSCL~\cite{zheng2023zscl}\extimg & \textbf{51.9} & 62.8 & 35.8 & 24.9 & 24.4 & 30.7 \\
RanPAC (frozen)~\cite{mcdonnell2023ranpac} & 40.7 & 66.6 & 41.4 & 66.9 & 59.0 & 31.7 \\
RanPAC w/ FSA~\cite{mcdonnell2023ranpac} & 45.9 & \textbf{72.3} & \textbf{43.2} & \textbf{75.3} & 76.7 & \textbf{33.5} \\
Sequential FT\withmem & 49.0 & 65.7 & 42.3 & 72.4 & \textbf{77.1} & 29.1 \\
\midrule
\refrow Joint fine-tuning & 55.3 & 78.1 & 50.9 & 83.5 & 89.1 & 54.2 \\
\bottomrule
\end{tabular}
\end{table}

\label{sec:learners}

\section{Conclusion}
\label{sec:discussion}
\label{sec:conclusion}
We asked whether the current ODCL benchmarks still make methods with pre-trained models face the stability-plasticity dilemma, now that isolation moves it to routing, and found that they largely do not. The reason is that each dataset carries its own signature and lies close to the pre-training data: routing is easy, frozen features suffice, and a baseline as simple as RouteDumb outperforms the published methods. The routing and feature gaps measure these two properties on any set of datasets. Using them, we kept the setting and selected six collections on which both gaps are large. On these collections, routing errors cause forgetting although no module changes, no published method closes the gap to joint fine-tuning, and adapting the image encoder works best. These gaps, however, depend on the backbone: as pre-training data grows, a collection far from it today may come close to it. The difficulty of a benchmark should therefore be checked again whenever the backbone changes, and the two gaps provide a simple way to do so. We hope that these collections and this test will help evaluate this dilemma correctly in continual image classification.
\paragraph{Acknowledgements.} This work was supported in part by the Institute of Information \& Communications Technology Planning \& Evaluation (IITP) grant funded by the Korean Government (MSIT) (No. RS-2024-00457882, National AI Research Lab Project).
\label{endmain}

{\small
\bibliographystyle{ieeenat_fullname}
\bibliography{refs}
}
\clearpage
\renewcommand{\thetable}{A\arabic{table}}
\renewcommand{\thefigure}{A\arabic{figure}}
\setcounter{table}{0}\setcounter{figure}{0}
\begin{center}{\Large\textbf{Appendix}}\end{center}
\appendix
\makeatletter\providecommand{\colfig}{\if@twocolumn\linewidth\else0.5\linewidth\fi}\makeatother
\noindent The appendix is organized as follows: Appendix~\ref{app:mtil} details the evaluation rules of ODCL and X-TAIL, RouteDumb, and its results on X-TAIL; Appendix~\ref{app:cil} completes the diagnosis of the current benchmarks, with forgetting through routing on ODCL and the routing and feature gaps on CIL, ODCL and X-TAIL; Appendix~\ref{app:data} describes our benchmark: how we build and divide each collection, the collections we screened, and the results of all methods.

\section{RouteDumb on ODCL and X-TAIL}
\label{app:mtil}
\label{app:xtail}
\label{app:lda}

\subsection{Evaluation rules}
ODCL (CoLeCLIP~\cite{li2024coleclip}, used unchanged by DPeCLIP~\cite{lu2025dpeclip}) and X-TAIL (RAIL~\cite{xu2024rail}, used by LADA~\cite{luo2025lada}) both withhold the task at test time; they differ in the candidate classes. ODCL uses the 11 MTIL datasets, scores a test image among the classes of the datasets seen so far, merges a class name shared by several datasets into one column with pooled templates, and scores datasets not yet learned by zero-shot CLIP over their own classes, with each dataset's templates. X-TAIL uses 10 datasets (no CIFAR-100), scores every image among the classes of all 10 datasets at every step, keeps shared names as separate columns, and uses a single prompt, ``a photo of a \{\}.''

\subsection{RouteDumb}
\label{app:routedumb}
\label{app:anatomy}

\paragraph{Statistics.}
For every class $c$ seen so far, the router stores the mean $\mu_c$ of the frozen CLIP image features of its training images, and one covariance matrix $\Sigma$ shared by all classes. Both are sums over images, so that they are updated exactly when a task arrives, without storing any image and without revisiting past data: the router after task $t$ is identical to the one fitted on all tasks at once, and it forgets nothing. Its memory is one $d$-dimensional mean per class and one $d\times d$ covariance matrix (3.5\,MB on ODCL).

\paragraph{Routing.}
A test feature $z$ is scored against every seen class with the linear discriminant $g_c(z) = \mu_c^\top \Sigma^{-1} z - \tfrac{1}{2}\,\mu_c^\top \Sigma^{-1}\mu_c$, and the router returns the task $\hat t$ that owns the class with the highest score. RouteDumb then classifies $z$ among the classes of $\hat t$ only, adding the logits of that task's probe to the zero-shot logits.

\paragraph{Constants.}
The two constants of RouteDumb, the weight decay of the probe ($10^{-3}$) and the weight of its logits (4.0), are selected on held-out subsets of the training sets, never on test data, and are kept fixed on every benchmark.

\paragraph{Few images per class.} A nearest-class-mean (NCM) router and the LDA router of RouteDumb both accumulate class statistics and store no image, and a few labeled images per class suffice: they route 96.9\% of the ODCL test images to their own dataset with one image per class for NCM, and 97.9\% with two for LDA (Figure~\ref{fig:router}); X-TAIL behaves similarly.

{\setlength{\intextsep}{4pt}
\begin{figure}[h]
\centering
\includegraphics[width=\colfig]{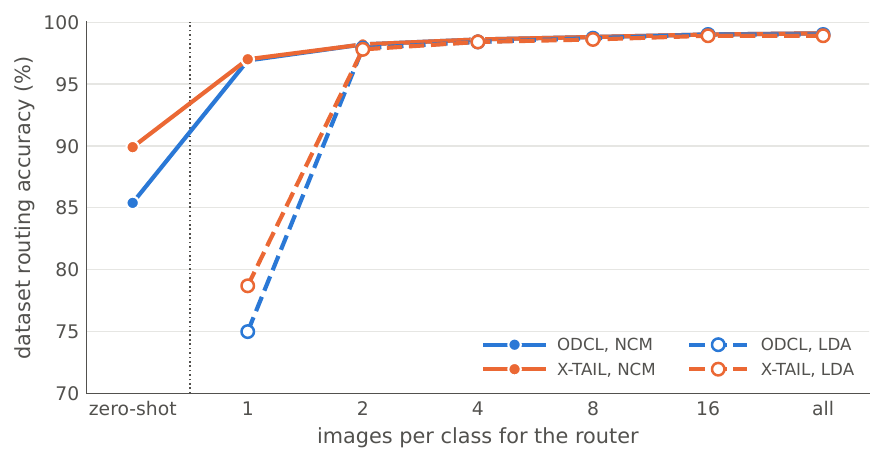}
\caption{\textbf{Routing accuracy} on ODCL and X-TAIL: share of test images routed to their own dataset, against the number of labeled images per class available to the router. NCM: class means; LDA: class means and one shared covariance; zero-shot: class names only.}
\label{fig:router}
\end{figure}}
\begin{table}[t]
\centering
\footnotesize
\caption{\textbf{Memory of the ODCL methods.} Extra memory beyond frozen CLIP (MB), in parameters and in data, and whether a trained parameter is shared across tasks. \emph{Last}: Table~\ref{tab:decomp}. \extimg: its first autoencoder is trained on Tiny-ImageNet (100k images), an external image set.}
\label{tab:anatomy}
\setlength{\tabcolsep}{4pt}
\begin{tabular}{l c c c c}
\toprule
Method & Param. (MB) & Data (MB) & Shared & \emph{Last} \\
\midrule
DPeCLIP & 396 & 2.5 & no & 84.6 \\
CoLeCLIP & 2.4 & 0 & yes & 79.5 \\
ConDU & 51 & 2.5 & yes & 80.8 \\
MoE-Adapters & 622 & 0\extimg & yes & 81.1 \\
RouteDumb (ours) & 4.9 & 3.5 & no & 86.4 \\
\bottomrule
\end{tabular}
\end{table}

\paragraph{Memory.} RouteDumb is the simplest of the ODCL methods: it trains no parameter shared across tasks, and its extra memory is among the smallest (Table~\ref{tab:anatomy}; only CoLeCLIP adds less).

\noindent All these methods keep CLIP's pre-trained weights, add per-task parameters, and select which of them answers a test image, explicitly with a router or implicitly with one argmax over all classes. Prototypes and class statistics summarize the training images of past tasks, so we count them as data memory, although they store no image; the parameter memory of every method also grows with each task.

\subsection{X-TAIL results}
\label{app:xtailres}
Table~\ref{tab:decomp_xtail} shows the results of RouteDumb on the X-TAIL benchmark. RouteDumb is on par with LADA~\cite{luo2025lada} with the full training sets (86.4 against 86.9 \emph{Last}) and within 1.2 points of it with 16 images per class (81.9 against 83.1). X-TAIL does not indicate whether the dataset of a test image has been learned, so that RouteDumb uses the gate of RAIL~\cite{xu2024rail} there: zero-shot CLIP first predicts among all classes, and the router and the probe answer only if the predicted class belongs to a learned dataset. Its \emph{Transfer} is therefore that of zero-shot CLIP, up to the class names shared by several datasets.

\begin{table*}[t]
\centering
\scriptsize
\caption{\textbf{X-TAIL}, Order I: \emph{Last} (\%) per dataset, then the means of \emph{Last}, \emph{Transfer} and \emph{Avg}. Dual-RAIL does not run in the full-shot setting. Zero-shot CLIP does not depend on the number of training images, so its row is given once. --: not reported. Bold: best method per mean; underlined: second best.}
\label{tab:decomp_xtail}
\setlength{\tabcolsep}{3.5pt}
\begin{tabular}{l cccccccccc ccc}
\toprule
 & \multicolumn{10}{c}{Last per dataset} & & & \\
\cmidrule(lr){2-11}
Method & Aircraft & Caltech101 & DTD & EuroSAT & Flowers & Food & MNIST & Pets & Cars & SUN397 & Last & Transfer & Avg \\
\midrule
\multicolumn{14}{l}{\emph{Full-shot}} \\
Zero-shot CLIP & 23.8 & 74.3 & 36.4 & 37.4 & 64.1 & 83.4 & 43.9 & 87.8 & 65.5 & 60.8 & 57.7 & -- & -- \\
ZSCL~\cite{zheng2023zscl} & 33.8 & 80.4 & 60.2 & 31.1 & 85.8 & 91.3 & 80.4 & 93.7 & 84.9 & 79.0 & 72.1 & 59.0 & 64.5 \\
MoE-Adapters~\cite{yu2024moeadapters} & 51.9 & 79.0 & 64.2 & 51.5 & 95.1 & 87.6 & 96.4 & 89.1 & 84.4 & 74.0 & 77.3 & 56.4 & 67.2 \\
Primal-RAIL~\cite{xu2024rail} & 45.8 & 94.1 & 70.7 & 94.2 & 96.5 & 89.0 & 98.1 & 93.5 & 82.0 & 76.5 & 84.0 & -- & 72.8 \\
LADA~\cite{luo2025lada} & 55.5 & 96.2 & 75.8 & 95.8 & 98.4 & 89.6 & 98.8 & 94.5 & 87.3 & 77.2 & \textbf{86.9} & \textbf{61.9} & \textbf{75.2} \\
RouteDumb (ours) & 52.7 & 92.7 & 74.3 & 95.7 & 98.1 & 89.3 & 98.8 & 93.9 & 86.7 & 82.2 & \underline{86.4} & \underline{61.3} & \underline{73.4} \\
\midrule
\multicolumn{14}{l}{\emph{16 images per class}} \\
ZSCL~\cite{zheng2023zscl} & 33.1 & 75.3 & 43.5 & 35.2 & 74.6 & 87.4 & 50.4 & 84.2 & 77.3 & 73.4 & 63.4 & 59.0 & 60.0 \\
MoE-Adapters~\cite{yu2024moeadapters} & 43.2 & 78.7 & 57.6 & 32.8 & 79.4 & 86.0 & 86.7 & 87.8 & 78.2 & 74.2 & 70.5 & 56.0 & 63.0 \\
Primal-RAIL~\cite{xu2024rail} & 44.2 & 94.6 & 66.8 & 85.9 & 96.3 & 86.8 & 91.6 & 91.5 & 80.6 & 75.4 & 81.4 & -- & 71.1 \\
Dual-RAIL~\cite{xu2024rail} & 45.5 & 94.6 & 68.6 & 87.7 & 97.2 & 86.9 & 92.8 & 91.4 & 81.9 & 75.9 & \underline{82.3} & -- & \underline{71.3} \\
LADA~\cite{luo2025lada} & 49.6 & 93.7 & 69.3 & 86.9 & 96.7 & 86.9 & 93.8 & 93.7 & 84.6 & 76.0 & \textbf{83.1} & \textbf{61.5} & \textbf{72.7} \\
RouteDumb (ours) & 46.4 & 91.6 & 69.5 & 88.0 & 97.0 & 85.6 & 93.3 & 90.1 & 82.7 & 74.5 & 81.9 & \underline{61.3} & 71.0 \\
\bottomrule
\end{tabular}
\end{table*}

\section{Further diagnosis of the current benchmarks}
\label{app:cil}

\label{sec:cil_baseline}
\begin{table}[t]
\centering
\scriptsize
\caption{\textbf{CIL}, \emph{Last} (\%) after 10 tasks. Joint linear probe and joint fine-tuning: references trained on all classes at once (they need every past feature or image), not continual learners. FSA: first-session adaptation. \withmem: 20 stored images per past class; \extimg: external image set; \llmtxt: LLM class descriptions. RAPF, MG-CLIP and GR4CIL on CIFAR-100 and ImageNet-R: published numbers, on the authors' splits. Bold: best continual method per column.}
\label{tab:cil_full}
\setlength{\tabcolsep}{2.7pt}
\begin{tabular}{l ccccc}
\toprule
 & CIFAR-100 & ImageNet-R & CUB-200 & Cars-196 & Aircraft \\
\midrule
$\Gfeat$ & 8.5 & 5.5 & 3.3 & 4.0 & 19.2 \\
\midrule
Zero-shot CLIP & 68.2 & 73.2 & 55.4 & 64.7 & 24.3 \\
\midrule
RAPF~\cite{huang2024rapf} & 79.0 & 80.3 & 76.6 & 82.0 & 41.5 \\
MG-CLIP~\cite{huang2025mgclip} & 80.6 & 82.7 & 67.4 & 74.4 & 37.2 \\
GR4CIL~\cite{gr4cil}\llmtxt & 83.2 & \textbf{84.2} & 62.7 & 74.3 & 31.4 \\
AttriCLIP~\cite{wang2023attriclip} & 68.3 & 77.0 & 53.7 & 63.7 & 21.4 \\
CoFiMA~\cite{marouf2024cofima} & 69.2 & 70.4 & 48.8 & 57.5 & 26.1 \\
PROOF~\cite{zhou2025proof}\withmem & 70.1 & 78.3 & 78.7 & 84.0 & 49.8 \\
PROOF & 36.8 & 47.8 & 50.2 & 55.7 & 23.0 \\
LADA~\cite{luo2025lada} & 61.3 & 70.1 & 56.5 & 66.2 & 24.8 \\
ZSCL~\cite{zheng2023zscl}\extimg & 79.2 & 80.7 & 52.7 & 62.7 & 22.9 \\
\midrule
RanPAC (frozen)~\cite{mcdonnell2023ranpac} & 81.7 & 81.5 & 81.1 & 85.9 & 53.3 \\
RanPAC w/ FSA~\cite{mcdonnell2023ranpac} & \textbf{85.5} & 83.9 & \textbf{82.3} & \textbf{89.2} & \textbf{58.2} \\
\midrule
Joint linear probe & 82.5 & 83.2 & 81.7 & 87.7 & 54.3 \\
Joint fine-tuning & 91.0 & 88.7 & 85.0 & 91.7 & 73.6 \\
\bottomrule
\end{tabular}
\end{table}

\begin{table}[t]
\centering
\caption{\textbf{Routing and feature gaps} on the current benchmarks (shaded) and on our collections, \emph{Last} (\%), task withheld, for three backbones. Probe: joint linear probe on frozen features; $\Gfeat$ = joint FT $-$ probe; $\Groute$ = \hit FT $-$ \hit LDA.}
\label{tab:twogap}
\setlength{\tabcolsep}{2.3pt}\footnotesize
\begin{tabular}{l c c c c c c}
\toprule
 & Joint FT & Probe & $\Gfeat$ & hit FT & hit LDA & $\Groute$ \\
\midrule
\multicolumn{7}{l}{\emph{CLIP}} \\
\refrow ODCL (11 datasets) & 90.0 & 86.5 & 3.5 & 99.4 & 98.9 & 0.5 \\
\refrow X-TAIL (10 datasets) & 90.1 & 87.1 & 3.1 & 99.4 & 98.9 & 0.5 \\
EgoObjects & 55.3 & 36.0 & 19.3 & 58.9 & 45.4 & 13.5 \\
ScanNet++ & 78.1 & 66.2 & 11.9 & 81.0 & 69.0 & 12.0 \\
VISOR & 50.9 & 36.8 & 14.1 & 54.7 & 45.1 & 9.6 \\
FathomNet & 83.5 & 69.7 & 13.8 & 86.7 & 71.6 & 15.2 \\
BIOSCAN-5M & 89.1 & 63.6 & 25.5 & 90.3 & 68.1 & 22.1 \\
fMoW-Sentinel & 54.2 & 29.2 & 25.0 & 67.7 & 46.6 & 21.1 \\
\midrule
\multicolumn{7}{l}{\emph{SigLIP}~\cite{zhai2023siglip}} \\
\refrow ODCL (11 datasets) & 91.9 & 89.2 & 2.7 & 99.5 & 98.8 & 0.7 \\
EgoObjects & 58.8 & 30.3 & 28.5 & 62.2 & 38.2 & 24.0 \\
ScanNet++ & 79.7 & 54.1 & 25.6 & 82.5 & 56.9 & 25.6 \\
VISOR & 52.0 & 33.3 & 18.7 & 55.9 & 40.9 & 15.0 \\
FathomNet & 82.8 & 62.1 & 20.7 & 86.0 & 63.9 & 22.0 \\
BIOSCAN-5M & 88.3 & 57.8 & 30.5 & 89.7 & 57.3 & 32.4 \\
fMoW-Sentinel & 53.5 & 28.2 & 25.3 & 67.5 & 44.4 & 23.1 \\
\midrule
\multicolumn{7}{l}{\emph{SigLIP 2}~\cite{tschannen2025siglip2}} \\
\refrow ODCL (11 datasets) & 92.2 & 90.2 & 2.0 & 99.5 & 98.8 & 0.6 \\
EgoObjects & 60.5 & 30.1 & 30.4 & 63.7 & 38.8 & 24.9 \\
ScanNet++ & 80.9 & 53.3 & 27.6 & 83.5 & 56.0 & 27.5 \\
VISOR & 54.8 & 32.0 & 22.9 & 58.4 & 40.2 & 18.2 \\
FathomNet & 83.7 & 61.0 & 22.7 & 86.7 & 63.7 & 23.0 \\
BIOSCAN-5M & 88.7 & 53.3 & 35.4 & 90.1 & 54.7 & 35.4 \\
fMoW-Sentinel & 54.9 & 26.5 & 28.5 & 68.4 & 42.1 & 26.3 \\
\bottomrule
\end{tabular}
\end{table}

\begin{figure}[t]
\centering
\includegraphics[width=\colfig]{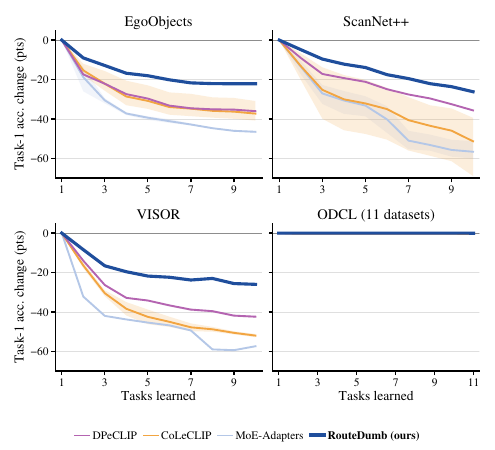}
\caption{\textbf{Forgetting through routing, our collections against ODCL.} Change in the accuracy on the first task as the later tasks are learned, in points, task withheld, same scale in every panel. On our collections, it falls for every method; on ODCL (bottom right), the four curves stay within 0.5 points of 0.}
\label{fig:forgetting_odcl}
\end{figure}

\paragraph{Forgetting through routing.} In Figure~\ref{fig:forgetting_odcl}, we plot the three collections of Figure~\ref{fig:forgetting} next to ODCL, on the same scale. On our collections, the accuracy on the first task falls by 22.1 (RouteDumb, EgoObjects) to 57.4 points (MoE-Adapters, VISOR) as the later tasks are learned. On ODCL, it changes by at most 0.5 points over the ten later datasets, as routing among datasets is easy.

\paragraph{Gaps in CIL.}
In standard CIL, a task is a group of classes drawn at random from one dataset, and CIL methods keep one classifier over all seen classes without predicting a task. We therefore report $\Gfeat$ alone on the standard CIL datasets (Table~\ref{tab:cil_full}), and both gaps on our collections, whose tasks follow a rule. The feature gap is at most 5.5 points on ImageNet-R, CUB-200 and Stanford Cars. On CIFAR-100, it is 8.5 points, which we partly attribute to a resolution mismatch: its $32\times32$ images are upsampled seven-fold to the input resolution of pre-training, a shift that fine-tuning can absorb and a frozen encoder cannot. FGVC-Aircraft is the exception, with a feature gap of 19.2 points.

\paragraph{Closed-form heads on CIL.}
On CIL, closed-form heads on frozen features play the role of RouteDumb. RanPAC~\cite{mcdonnell2023ranpac} (frozen) outperforms every CLIP-based method that we run on our splits, although it only accumulates class statistics, and even on FGVC-Aircraft, where the feature gap is large (53.3, against 49.8 for PROOF with stored images and 22.9 for ZSCL). With first-session adaptation (FSA)~\cite{panos2023fsa}, RanPAC gains another 1.2 to 4.9 points. The published numbers of RAPF, MG-CLIP and GR4CIL, obtained on other splits, are higher only on CIFAR-100 and ImageNet-R; on their splits, RanPAC w/ FSA still outperforms all three on CIFAR-100 (85.4 against at most 83.2). This result is known~\cite{mcdonnell2023ranpac,panos2023fsa}, and our finding on ODCL confirms it in a second, more challenging setting.

\paragraph{Gaps in ODCL and X-TAIL.}
Table~\ref{tab:twogap} reports the accuracies and \hit values behind both gaps, on the current benchmarks and on our collections. Both gaps are at most 3.5 points on ODCL, with CLIP and both SigLIP backbones, and on X-TAIL, but large on each of our collections.

\section{Our benchmark}
\label{app:data}
\label{app:balanced}
\label{app:fmow}
\label{app:domainnet}
\label{app:ego}

\subsection{The six collections}
\label{app:collections}

\begin{figure*}[!t]
\centering
\includegraphics[width=\textwidth,height=0.80\textheight,keepaspectratio]{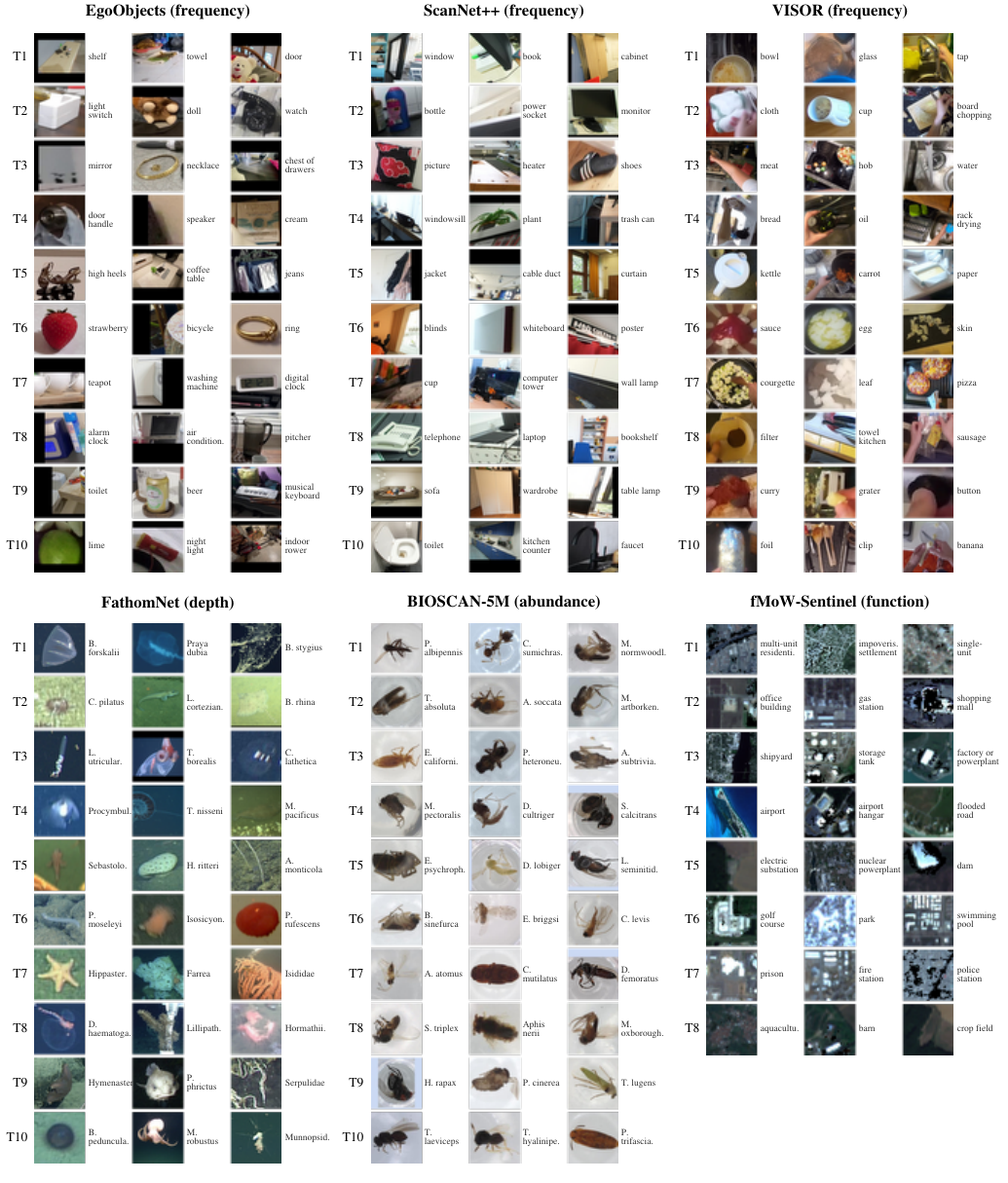}
\caption{\textbf{The six collections of our benchmark}, one panel per collection with the order that divides it into tasks: one row per task, three training images per row, each from a different class of that task.}
\label{fig:collections_mosaic}
\end{figure*}

Figure~\ref{fig:collections_mosaic} shows three training images per task. On EgoObjects, ScanNet++, VISOR and FathomNet, we crop each annotated object to a square slightly larger than its box, skip objects too small to recognize, and resize the crop to 224 pixels. On every collection, training and test images come from disjoint participants, scenes, videos, dives or specimens, or from the official splits (fMoW-Sentinel); we keep the classes with enough training and test images and cap the number of images per class. Every order is computed from the metadata of the collection only.

\paragraph{EgoObjects.}
We use the official training and evaluation annotations, whose participants do not overlap, and keep 268 categories (50,289 training and 12,883 test crops). The frequency of a category is its number of annotated boxes in the whole release; the categories are sorted by decreasing frequency and cut into ten tasks, eight of 27 categories and two of 26. Tasks 1 to 4 hold only categories of the official frequent tier, and task 10 only categories of the rare tier.

\paragraph{ScanNet++.}
We split the 906 scenes of the official training and validation lists at random into 725 training and 181 test scenes, so that no object appears in both, and crop the objects of 61 classes from the DSLR images (32,509 training and 8,086 test crops). The box of an object comes from the projection of the annotated 3D mesh into the DSLR images, and we keep up to three views per object in which it is fully visible and large enough. We merge spelling variants of the labels and drop structural and generic labels (\eg, wall, floor, object). The classes are sorted by decreasing number of objects in the training scenes and cut into ten tasks, one of 7 classes and nine of 6.

\paragraph{VISOR.}
We crop the objects of 100 classes from the masks of the training and validation videos, used for training and test (17,430 training and 4,397 test crops). These videos are disjoint, and the validation videos include kitchens unseen in training. The classes are the EPIC-KITCHENS-100 noun classes, without body parts, non-objects and large surfaces. They are sorted by decreasing number of mentions in the EPIC-KITCHENS-100 training narrations and cut into ten tasks of 10 classes.

\paragraph{FathomNet.}
We crop the expert boxes of 147 kinds of deep-sea organisms, mostly species, from the frames of the MBARI underwater vehicles, which record the depth of each frame, and assign whole dives to training or test (26,217 training and 6,290 test crops). The taxa are sorted by the median depth of their boxes, from shallow to deep, and cut into ten tasks, seven of 15 taxa and three of 14.

\paragraph{BIOSCAN-5M.}
We use the specimen crops released with the dataset, the official training split for training, and the official validation and test splits, which share no specimen with it, for test. We keep the 482 species with at least 100 training images (82,528 training and 18,830 test images). The abundance of a species is its number of specimens among the 5.15 million of the whole dataset; the species are sorted by decreasing abundance and cut into ten tasks, eight of 48 species and two of 49.

\paragraph{fMoW-Sentinel.}
We use the red, green and blue bands of the Sentinel-2 images, at 10 meters per pixel, resized to 224 pixels, with the official training split for training (at most 2,000 images per class) and the official validation split for test (108,397 training and 78,917 test images). The tasks are the eight function categories of the land-based classification standards (LBCS: residence, sales and services, manufacturing, transportation, utilities, arts and recreation, institutions, agriculture), of 3 to 15 classes, in the order of their LBCS codes. We drop the six fMoW classes that have no function or whose function holds fewer than three classes, which leaves 56 of 62.

\subsection{Division into tasks}
\label{app:divisions}

\paragraph{Orders against other divisions.}
In Table~\ref{tab:split}, we compare our orders with other divisions of each collection, which leave the feature gap unchanged. These divisions group the classes by WordNet hypernym (EgoObjects), room type or semantic category (ScanNet++), EPIC-KITCHENS noun category (VISOR), or taxonomy (FathomNet, BIOSCAN-5M). Grouping related classes keeps most confusions within a task and usually routes more easily (\eg, 6.9 against 22.1 points for the families and the abundance order of BIOSCAN-5M). Our orders, fixed by metadata for their realism, route almost as hard as a random division: over random partitions into tasks of the same sizes, $\Groute$ differs from that of the order by at most 1.4 points on every collection.

\begin{table}[h]
\centering
\caption{\textbf{Routing gap for each division} of the six collections. Each division other than ours groups the classes by the named criterion and packs these groups into at most 10 tasks of similar size. Bold: our division.}
\label{tab:split}
\setlength{\tabcolsep}{4pt}\footnotesize
\begin{tabular}{l l c}
\toprule
Collection & Division & $\Groute$ \\
\midrule
EgoObjects & 17 WordNet groups & 12.1 \\
 & \textbf{frequent $\to$ rare} & \textbf{13.5} \\
\midrule
ScanNet++ & 8 room types & 10.4 \\
 & 10 semantic categories & 9.2 \\
 & \textbf{common $\to$ rare} & \textbf{12.0} \\
\midrule
VISOR & 19 noun categories & 10.9 \\
 & \textbf{frequent $\to$ rare} & \textbf{9.6} \\
\midrule
FathomNet & 28 taxonomic classes & 12.0 \\
 & \textbf{shallow $\to$ deep} & \textbf{15.2} \\
\midrule
BIOSCAN-5M & 103 families & 6.9 \\
 & \textbf{abundant $\to$ rare} & \textbf{22.1} \\
\midrule
fMoW-Sentinel & \textbf{8 LBCS functions} & \textbf{21.1} \\
\bottomrule
\end{tabular}
\end{table}

\subsection{Screening}
\label{app:screen}
\label{app:where}
\label{app:candidates}

\begin{table}[t]
\centering
\scriptsize
\caption{\textbf{Both gaps on the collections we screened}, in points. Year: publication year of the dataset paper. Tasks are separate datasets (top) or divisions of one collection (bottom). Bold: the six collections of our benchmark.}
\label{tab:candidates}
\setlength{\tabcolsep}{3pt}
\begin{tabular}{l c l c c}
\toprule
Collection & Year & Tasks & $\Gfeat$ & $\Groute$ \\
\midrule
\multicolumn{5}{l}{\emph{Separate datasets}} \\
ODCL (11 datasets) & 1998--2019 & datasets & 3.5 & 0.5 \\
ImageNet-R/S/A, ObjectNet & 2019--2021 & datasets & 6.5 & 6.2 \\
CUB-200 + NABirds & 2011, 2015 & datasets & 10.1 & 11.2 \\
Two medical datasets & 2016--2019 & datasets & 0.4 & 0.0 \\
\midrule
\multicolumn{5}{l}{\emph{Divisions of one collection}} \\
SUN397 & 2010 & 16 scene groups & 0.6 & 2.3 \\
Stanford Cars & 2013 & 49 makes & 4.0 & 2.1 \\
FGVC-Aircraft & 2013 & 30 manufacturers & 19.2 & 13.6 \\
ADE20K & 2017 & objects, parts & 15.9 & 16.0 \\
fMoW-WILDS & 2018 & 9 functions & 19.0 & 18.1 \\
DomainNet, non-photo & 2019 & 24 divisions & 8.5 & 13.9 \\
DomainNet-Quickdraw & 2019 & 24 divisions & 14.0 & 18.5 \\
Open Images & 2020 & 90 groups & $-$1.6 & 5.2 \\
Million-AID & 2021 & 28 groups & 2.2 & 2.2 \\
iNat-2021 (full) & 2021 & 3 kingdoms & 11.5 & 0.3 \\
iNat-2021 Aves & 2021 & 147 families & 10.6 & 10.6 \\
DF20-mini fungi & 2022 & 6 genera & 18.7 & 12.3 \\
SnakeCLEF23 & 2023 & 379 genera & 24.3 & 33.8 \\
\textbf{fMoW-Sentinel} & \textbf{2022} & \textbf{8 functions} & \textbf{25.0} & \textbf{21.1} \\
\textbf{FathomNet} & \textbf{2022} & \textbf{depth} & \textbf{13.8} & \textbf{15.2} \\
\textbf{VISOR} & \textbf{2022} & \textbf{frequency} & \textbf{14.1} & \textbf{9.6} \\
\textbf{EgoObjects} & \textbf{2023} & \textbf{frequency} & \textbf{19.3} & \textbf{13.5} \\
\textbf{ScanNet++} & \textbf{2023} & \textbf{frequency} & \textbf{11.9} & \textbf{12.0} \\
\textbf{BIOSCAN-5M} & \textbf{2024} & \textbf{abundance} & \textbf{25.5} & \textbf{22.1} \\
\bottomrule
\end{tabular}
\end{table}

\noindent Table~\ref{tab:candidates} lists both gaps on the collections we screened; half fail one of the two conditions. Separate datasets route easily, even within one domain, as each carries its own signature. Everyday photos (\eg, Stanford Cars, SUN397, Open Images) have a small feature gap, and Million-AID (remote sensing) and the two medical datasets, NCT-CRC-HE-100K and BreakHis, have both gaps small. Broad groups of natural images, such as the kingdoms of iNat-2021, lie far from the pre-training data but are visually distinct, and route almost perfectly. Of the six collections set aside for contamination, we use FGVC-Aircraft only as a standard CIL dataset (Appendix~\ref{app:cil}). SnakeCLEF has a low accuracy ceiling (joint fine-tuning: 47.1), DF20 has only 6 genera, and pooling DomainNet's non-photo styles lowers $\Gfeat$.

\subsection{Results}
\label{app:full}
\label{app:siglip}
Table~\ref{tab:leaderboard_full} reports, for every method on our benchmark, including CIL methods not in Table~\ref{tab:leaderboard}, \emph{Last} after the final task, which ODCL and CIL measure in the same way, with the task withheld. The ODCL comparison, with \emph{Transfer}, is in Table~\ref{tab:odcl_everyday}.

\begin{table}[!htbp]
\centering
\caption{\textbf{Methods on our benchmark}, \emph{Last} (\%) after the final task, task withheld: ODCL methods, then CIL methods. Bold: best method per column. \extimg: external image set; \withmem: 20 stored images per past class; \llmtxt: class descriptions generated by an LLM. FSA: encoder fine-tuned on the first task only.}
\label{tab:leaderboard_full}
\setlength{\tabcolsep}{0.85pt}\footnotesize
\begin{tabular}{l cccccc}
\toprule
 & Ego. & ScanN. & VISOR & Fathom. & BIOSCAN & fMoW-S. \\
\midrule
\refrow Zero-shot CLIP & 40.3 & 48.3 & 26.9 & 1.8 & 0.7 & 6.8 \\
\midrule
\multicolumn{7}{l}{\emph{ODCL methods}} \\
DPeCLIP~\cite{lu2025dpeclip} & 42.4 & 60.0 & 33.1 & 36.2 & 29.4 & 20.2 \\
CoLeCLIP~\cite{li2024coleclip} & 43.1 & 56.4 & 35.4 & 40.6 & 28.5 & 13.7 \\
ConDU~\cite{gao2026condu} & 46.6 & 61.0 & 35.3 & 31.9 & 27.1 & 25.5 \\
MoE-Adapters~\cite{yu2024moeadapters}\extimg & 37.3 & 44.9 & 22.7 & 29.8 & 14.8 & 22.6 \\
RouteDumb (ours) & 40.2 & 64.8 & 39.1 & 65.9 & 63.7 & 30.4 \\
\midrule
\multicolumn{7}{l}{\emph{CIL methods}} \\
Sequential FT & 14.6 & 16.6 & 7.9 & 11.9 & 10.0 & 11.4 \\
LADA~\cite{luo2025lada} & 26.0 & 50.8 & 22.2 & 32.1 & 14.9 & 9.6 \\
PROOF~\cite{zhou2025proof} & 19.7 & 9.0 & 9.8 & 13.6 & 12.7 & 9.4 \\
PROOF\withmem & 41.4 & 58.1 & 35.3 & 57.2 & 54.5 & 15.9 \\
SLCA++~\cite{zhang2024slcapp} & 26.7 & 55.5 & 31.1 & 38.3 & 31.6 & 20.3 \\
EASE~\cite{zhou2024ease} & 45.0 & 64.1 & 37.3 & 60.3 & 62.4 & 20.3 \\
InfLoRA~\cite{liang2024inflora} & 19.5 & 49.6 & 17.3 & 31.4 & 30.6 & 14.7 \\
RAPF~\cite{huang2024rapf} & 42.0 & 65.0 & 38.8 & 56.5 & 29.5 & 23.9 \\
MG-CLIP~\cite{huang2025mgclip} & 47.6 & 67.4 & 34.6 & 24.0 & 13.0 & 20.6 \\
ZSCL~\cite{zheng2023zscl}\extimg & \textbf{51.9} & 62.8 & 35.8 & 24.9 & 24.4 & 30.7 \\
AttriCLIP~\cite{wang2023attriclip} & 32.6 & 48.1 & 25.9 & 6.3 & 2.6 & 5.6 \\
GR4CIL~\cite{gr4cil}\llmtxt & 44.7 & 57.4 & 32.8 & 27.1 & 14.1 & 12.2 \\
RanPAC (frozen)~\cite{mcdonnell2023ranpac} & 40.7 & 66.6 & 41.4 & 66.9 & 59.0 & 31.7 \\
RanPAC w/ FSA~\cite{mcdonnell2023ranpac} & 45.9 & \textbf{72.3} & \textbf{43.2} & \textbf{75.3} & 76.7 & \textbf{33.5} \\
Sequential FT\withmem & 49.0 & 65.7 & 42.3 & 72.4 & \textbf{77.1} & 29.1 \\
\midrule
\refrow Joint fine-tuning & 55.3 & 78.1 & 50.9 & 83.5 & 89.1 & 54.2 \\
\bottomrule
\end{tabular}
\end{table}

\paragraph{Methods.}

All methods use the same images, class order and tasks, with the task withheld, and run with their published hyper-parameters, unchanged across collections, from the official code wherever it is released. DPeCLIP has no public code, and we use our reimplementation. For GR4CIL, we generate the class descriptions of our collections with an LLM, in the style of those released by the authors. A method that stores per-class statistics but no image (\eg, DPeCLIP, LADA, RAPF, RouteDumb) counts as exemplar-free. Joint fine-tuning uses one recipe on every collection, except on EgoObjects, where it over-fits the training participants and we select its learning rate and number of epochs on held-out participants.

\end{document}